\documentclass[letterpaper,journal]{IEEEtran}

\usepackage{amsmath,amsfonts,amssymb,amsthm}
\usepackage{array}
\usepackage{booktabs}
\usepackage{cite}
\usepackage{enumitem}
\usepackage{graphicx}
\usepackage{microtype}
\usepackage{textcomp}
\usepackage{url}

\usepackage{eso-pic}
\AddToShipoutPictureBG*{\AtPageLowerLeft{\put(\LenToUnit{0.5\paperwidth},\LenToUnit{0.36in}){\makebox(0,0)[c]{\parbox{\textwidth}{\centering\footnotesize This work has been submitted to the IEEE for possible publication. Copyright may be transferred without notice, after which this version may no longer be accessible.}}}}}

\newcommand{\PF}{\mathrm{PF}}
\newcommand{\clip}{\operatorname{clip}}

\newcommand{\nmkg}{\mathrm{Nm\,kg^{-1}}}

\newtheorem{proposition}{Proposition}
\renewcommand{\IEEEproofindentspace}{0pt}
\begin{document}

\title{Learning the Low-Dimensional Structure of Locomotion for Biomechanics-in-the-Loop Exoskeleton Control}

\author{Wanxin Chen, Yu Cao, Samer Mohammed%
\thanks{This work involved human subjects or animals in its research. Approval of all ethical and experimental procedures and protocols was granted by the Comit\'e de protection des personnes Sud-Ouest et Outre-Mer~II under Application No.~2024-A02569-38, and performed in line with the ethical principles outlined in the Declaration of Helsinki.}%
\thanks{Wanxin Chen and Samer Mohammed are with the Laboratoire Images, Signaux et Systèmes Intelligents, Universit\'e Paris-Est Cr\'eteil, F-94400 Vitry-sur-Seine, France. (e-mail: wanxin.chen@u-pec.fr; samer.mohammed@u-pec.fr).}
\thanks{Yu Cao is with the School of Electronic and Electrical Engineering, University of Leeds, LS2 9JT Leeds, U.K. (e-mail: y.cao1@leeds.ac.uk).}
}

\maketitle

\begin{abstract}
Estimators trained on a population bring the plantarflexor demand from the laboratory to a new wearer. Their accuracy shows that they transfer and leaves open what they carry over. This work characterizes the locomotor state that such an estimator learns and validates it in biomechanics-in-the-loop control of an ankle exoskeleton. SCALE is a causal estimator supervised by musculoskeletal analysis. It encodes wearable signals into one latent state and decodes walking condition, gait phase, and demand. An unseen wearer lies on the structure of the population, which gait phase, walking speed, and slope describe in three coordinates of a 128-dimensional state. Supervision decides this organization. A model trained on the demand alone reaches the same accuracy with a state dominated by the individual. The state carries the condition dependence of the demand specific to an unseen wearer and the departure of each stride from its nominal pattern before toe-off. With seven new participants and no retraining, the decoded phase kept the assistance synchronized with push-off through speed changes in every participant, and the peak followed the decoded demand of each wearer. A new wearer is known to the robot as an individual departure on a state that people share.
\end{abstract}

\begin{IEEEkeywords}
Wearable robotics, prosthetics and exoskeletons, physical human--robot interaction, representation learning, biomechanics-in-the-loop control.
\end{IEEEkeywords}

\section{Introduction}
\IEEEPARstart{P}{hysical} interaction between a robot and a person rests on what the robot knows about that person. Each action of the robot follows from a description of the current movement and of what the body requires, and the description has to hold for people whom the robot has not met. Wearable robots are the closest form of this interaction. They are attached to the limb, they act throughout the movement, and they are moving from the laboratory into daily life \cite{young2017state}. An exoskeleton acts in parallel with the muscles, and for it the description comprises the rhythm of the limb, the walking condition, and the demand on the muscles that it assists. At the ankle these are the plantarflexors, which adjust push-off from stride to stride \cite{neptune2009modular}, and their demand changes with walking speed \cite{farris2012mechanics} and with slope. The rhythm and the condition are sensed on the body. The demand is defined by musculoskeletal analysis of motion and force data \cite{delp2007opensim}, available only in the laboratory.

Two routes bring this description to a wearer outside the laboratory. The first acquires it on the wearer, from metabolic cost, from images of the muscle, or from electromyography \cite{zhang2017human,slade2022personalizing,nuckols2021individualization,durandau2022neuromechanical}, and it repeats a procedure or a person-specific model for every new wearer. The second route carries the description over from other people. An estimator is trained on the laboratory data of a population and applied to a new wearer from wearable sensors alone. Estimators of gait events, phase, and locomotion mode are robust across users and terrain \cite{medrano2023real,zhang2026data}, and learned estimators of joint moments hold on participants outside the training data and have commanded exoskeletons \cite{molinaro2022subject,molinaro2024estimating,molinaro2024task}. Estimation across wearers is thus established as feasible.

The evidence for the second route is accuracy on held-out participants. Accuracy shows that an estimator transfers to a new wearer, and the content that it carries over from the population remains open. An end-to-end estimator exposes only its input and its output, and estimators of equal accuracy can hold different internal states. The robot then acts on a wearer through a state whose relation to that wearer is unknown. Such a state can hold content of three kinds. One is common to people, one belongs to the individual, and one belongs to the stride being taken. The common part can be learned once and carried to every wearer. The other two are read from the signals of the wearer and are the parts that a controller has to feed back. The state is also learned in open loop, on walking without assistance. On the robot the loop is closed, since the torque acts on the gait that the estimator observes, and the validity of the state there has to be tested.

Motor science gives an expectation for the common part. The activity of the leg muscles in walking is described by a small number of synergies that share one rhythm \cite{ivanenko2004five,neptune2009modular}, and the kinematics of gait are modeled as a function of phase, speed, and slope \cite{embry2018modeling}. In spinal motor networks, the population activity during rhythmic movement is a low-dimensional rotation through the phases of the rhythm \cite{linden2022movement}, and the low-dimensional neural dynamics of a behavior are preserved across animals that perform it \cite{safaie2023preserved}. Locomotion is therefore expected to be low-dimensional and organized by a few variables that healthy individuals share. A state learned from the walking of a population would then describe a new wearer on coordinates that people have in common. Whether a learned state takes this organization may depend on the labels that train it. This expectation is untested on the state of a learned estimator of biomechanical demand.

\begin{figure}[h]
\centering
\includegraphics[width=0.9\columnwidth]{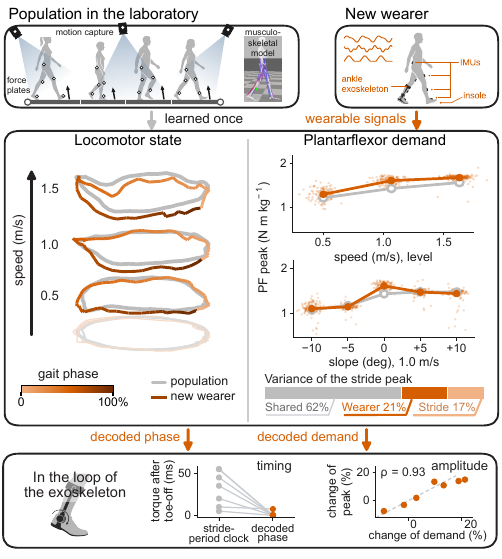}
\caption{A locomotor state learned once from a population describes a new wearer. It holds the shared coordinates of walking and the plantarflexor demand with the departures of the individual and of the stride, and it is used in the loop of an ankle exoskeleton.}
\label{fig:guide}
\end{figure}

This work addresses the knowledge that a wearable robot holds about a wearer it has never seen (Fig.~\ref{fig:guide}). The demand is quantified by a plantarflexor (PF) proxy obtained from musculoskeletal analysis. The proposed estimator SCALE encodes bilateral contact and lower-limb kinematic histories into one shared latent state, from which the locomotor context, the rhythm, and the PF proxy are decoded as three readouts. The low-dimensional organization of locomotion is treated as a hypothesis and tested on this state in wearers outside the training population, against models that differ from SCALE in their supervision. The state is then examined for the demand of the individual wearer and of the individual stride, and a biomechanics-in-the-loop control law places it in the loop of an ankle exoskeleton. The contributions are as follows.
\begin{enumerate}
    \item A wearer outside the training population lies on the structure that the shared state has in the population, without any adjustment, and the gait phase, the walking speed, and the slope describe most of this state. SCALE learns the state as a causal estimator from wearable signals under laboratory musculoskeletal supervision.
    \item Supervision by the variables of locomotion gives the walking condition a weight in the state that accuracy on the demand alone does not provide. The state carries the condition dependence of the demand specific to an unseen wearer and the departure of each stride before toe-off.
    \item The state holds in the control loop of an ankle exoskeleton with new participants, wearable sensors outside the dataset, and no retraining. A biomechanics-in-the-loop control law uses the decoded phase to keep the assistance synchronized with push-off through changes of speed and the decoded demand to scale its peak for each wearer.
\end{enumerate}

To the authors' knowledge, this is the first work to characterize the internal state of a learned estimator of biomechanical demand. It is also the first to place such a state in the control loop of a wearable robot as its observer and to test its validity there with new wearers, wearable sensors outside the training data, and no retraining.

\section{Related Work}
\subsection{Individualization on the Wearer}
The preferred assistance differs between wearers \cite{zhang2017human}, and one family of methods determines it on the wearer. Human-in-the-loop optimization tunes the parameters of a profile from metabolic cost over minutes of walking \cite{zhang2017human,slade2022personalizing}, and muscle dynamics measured by ultrasound individualize the profile of each wearer and task \cite{nuckols2021individualization}. Neuromechanical models driven by electromyography estimate the biological ankle torque online and depend on a person-specific model \cite{durandau2022neuromechanical}. Estimators of gait phase and mode have been adapted online to the wearer \cite{kang2025online}.

\subsection{Estimation Across Wearers}
\looseness=-1 A second family learns from a population and applies the result to a new wearer. Gait-event detection, continuous phase estimation, and locomotion-mode recognition are established interfaces between wearable sensing and lower-limb robot control \cite{tucker2015control,young2017state}. Temporal models estimate phase and mode in real time \cite{medrano2023real}, and adaptive oscillators and phase variables provide the phase from a periodic joint signal or from the motion of one segment \cite{zhang2026data,quintero2018continuous}. In hierarchical controllers these estimates schedule a torque or impedance profile \cite{tucker2015control}, whose amplitude is set in advance for the phase and the condition. Biomechanical quantities have followed the same route. Learned estimators are trained on laboratory-derived joint moments, run on wearable sensors, and hold on participants outside the training data \cite{molinaro2022subject,molinaro2024estimating}. In control, an instantaneous estimate is mapped to torque by a proportional law \cite{gasparri2019proportional,molinaro2024task}. The peak of the next stride has been updated from the estimated ankle moment of the preceding one \cite{yin2025stride}, and model-based or learned controllers compute torque from the current observations \cite{walters2026optimal,luo2024experiment}.

\subsection{Structure of Locomotion and Learned Representations}
Motor coordination in walking is low-dimensional \cite{ivanenko2004five,neptune2009modular}, and models of gait kinematics use a state that is designed on phase, speed, and slope \cite{embry2018modeling}. In legged robots, the internal state of a policy trained with privileged information has been examined by decoding the privileged quantities from it \cite{lee2020learning}. Learned representations of gait have been examined in neighboring settings. The layers of a learned exoskeleton control policy have been visualized by a low-dimensional embedding \cite{luo2026robust}, a gait manifold has been used to recognize the task during online personalization \cite{song2026continual}, and data-driven models of gait dynamics have given signatures specific to the individual \cite{winner2023discovering}. For estimators of biomechanical demand, the learned state has not been examined.

\section{Problem Formulation}
\label{sec:formulation}

\subsection{Estimation Problem}
At time $t$, the information available at runtime is the history of contact and lower-limb kinematic observations over a window of length $W$, $\mathbf{o}_{t-W+1:t}$. The quantity to be estimated is the locomotor state of the wearer, which has three parts. The context $\mathbf c_t$ comprises locomotion mode, speed, and grade. The rhythm $\mathbf r_t$ comprises the gait events and the gait phase of both legs. The third part is the plantarflexor demand of the stride.

The plantarflexor demand is quantified by the PF proxy. In this work, the PF proxy is defined as the combined contribution of the medial gastrocnemius (MG) and the soleus (SOL) to the ankle plantarflexion moment, normalized by the mass $m_s$ of participant $s$. For leg $\ell$,
\begin{equation}
    M_{\PF}^{(s,\ell)}(t)
    = \frac{M_{\mathrm{MG}}^{(s,\ell)}(t)
    + M_{\mathrm{SOL}}^{(s,\ell)}(t)}{m_s},
    \label{eq:pf_target}
\end{equation}
with plantarflexion positive and in units of $\nmkg$. The two contributions are obtained from the muscle forces computed by OpenSim static optimization \cite{delp2007opensim}.

The estimation problem is to learn a causal map
\begin{equation}
    \bigl(\widehat{\mathbf c}_t,\ \widehat{\mathbf r}_t,\ \widehat M_{\PF}(t)\bigr)=f\bigl(\mathbf{o}_{t-W+1:t}\bigr)
    \label{eq:estimation_problem}
\end{equation}
that holds for participants absent from training. The labels of the three parts require force plates, motion capture, and musculoskeletal analysis. They supervise training and score evaluation, and they are not available at runtime. 

\subsection{Representation Problem}
\label{sec:representation}
The map~\eqref{eq:estimation_problem} is specified by its outputs. Between the observations and the outputs it forms an internal state $\mathbf H_t$. The outputs do not fix this state, and two maps of equal accuracy can hold different states. For participant $s$ in walking condition $c$ at gait phase $\phi$, the state is written as
\begin{equation}
    \mathbf H_t=\boldsymbol\mu(c,\phi)+\boldsymbol\delta_s(c,\phi)+\boldsymbol\eta_t,
    \label{eq:state_decomposition}
\end{equation}
where $\boldsymbol\mu(c,\phi)$ is the mean state of a population in that condition and phase, $\boldsymbol\delta_s=\boldsymbol\mu_s-\boldsymbol\mu$ is the departure of the mean state $\boldsymbol\mu_s$ of the participant from it, and $\boldsymbol\eta_t=\mathbf H_t-\boldsymbol\mu_s(c,\phi)$ is the departure of the current stride. The first term is common to the population and depends only on the variables of locomotion. The second belongs to the participant and the third to the stride. On a balanced sample the variance of the state divides exactly among the three terms. The representation problem is to determine this division for a wearer outside the population, the number of coordinates that describe the common term, and the dependence of both on the supervision of the estimator. A common term that holds most of the variance on few coordinates describes a new wearer without any procedure on that wearer, and the two departures locate the individual and the stride relative to it.

\subsection{Stride-Level Formulation of Plantarflexor Demand}
\label{sec:decomposition}
The plantarflexor demand is divided in a corresponding way. Within a participant and a walking condition, the PF proxy of a stride has two parts with different roles in assistance. The first is the nominal pattern. It is set by the walking condition and the gait phase, repeats from stride to stride within a condition, and is already represented by a nominal assistance profile. The second is the departure of the individual stride from this pattern, which only an estimate of the current stride can supply. The plantarflexors deliver most of their force during push-off, so the departure of a stride is carried mainly by its peak. Toe-off ends push-off, and a plantarflexion torque delivered after it no longer supports propulsion. An estimate of the departure therefore serves the stride that produced it only if it is available before toe-off.

Strides are grouped by participant $s$, walking condition $c$, and leg $\ell$, and $\kappa=(s,c,\ell)$ denotes one such group, within which the nominal pattern is the same. Stance $k$ of a group begins at $t_0^{(k)}$ and ends at toe-off $t_{\mathrm{TO}}^{(k)}$. The departure of a stride is summarized by its amplitude. Let
\begin{equation}
    A_k(t)=\max_{t_0^{(k)}\leq t'\leq t} M_{\PF,k}(t'),\qquad
    A_k^{\star}=A_k\bigl(t_{\mathrm{TO}}^{(k)}\bigr)
    \label{eq:peaks}
\end{equation}
denote the amplitude reached by time $t$ in stance $k$ and the peak of that stance, and let $A_{\mathrm{ref}}^{(\kappa)}$ be the nominal amplitude of the group. The stride-specific demand is the peak $A_k^{\star}$ relative to $A_{\mathrm{ref}}^{(\kappa)}$. Assistance that follows the wearer's regulation of push-off scales with this ratio, and a ratio that arrives after toe-off is applied to the following stride.

The estimator is therefore assessed by whether it provides, at a decision instant $t_d^{(k)}<t_{\mathrm{TO}}^{(k)}$, an amplitude estimate $\widehat A_k$ that is closer to $A_k^{\star}$ than the nominal amplitude is. The measure of evaluation is the reduction of amplitude error,
\begin{equation}
    \bigl|A_k^{\star}-A_{\mathrm{ref}}^{(\kappa)}\bigr|-\bigl|A_k^{\star}-\widehat A_k\bigr| .
    \label{eq:amplitude_reduction}
\end{equation}
It is positive when the estimate of the current stride is better than the nominal amplitude. A later decision instant leaves less of the amplitude still to occur, at the cost of a shorter remaining stance.

\textit{Remark 1:} The measure~\eqref{eq:amplitude_reduction} differs from trajectory accuracy, which averages the error of $\widehat M_{\PF}(t)$ over all frames. An estimator can reproduce the nominal pattern with a small trajectory error and return the same amplitude in every stride, in which case the measure is zero. The same criterion applies to timing. A phase extrapolated from the period of the preceding stride is in error when the stride period changes, so the rhythm readout is assessed by whether it provides the phase within the stride in which it is used.

\subsection{Hypotheses}
\begin{enumerate}[label=\textbf{H\arabic*},leftmargin=*]
\item The state that an estimator learns from a laboratory population is organized by the gait phase, the walking speed, and the slope, which are the variables of locomotion. Wearers outside the population lie on this structure without any adjustment, and the common term of~\eqref{eq:state_decomposition} holds most of the variance of their state on few coordinates.
\item The supervision determines this organization. A state supervised by the variables of locomotion gives more weight to the walking condition than the wearable signals do, and at equal accuracy on the demand, a state supervised by the demand alone is dominated by the individual.
\item On this organization the state carries the demand beyond what the walking condition and the gait phase determine. This part consists of the dependence on condition that is specific to the wearer and of the departure of the current stride. The amplitude of the current stride, decoded before toe-off, is closer to the plantarflexor demand of that stride than the nominal amplitude of the wearer is.
\item The state remains valid in the control loop of a robot, with participants and wearable sensors outside the dataset, at walking speeds between those of the dataset, without retraining, and while assistance acts on the wearer. The decoded phase keeps the assistance within the push-off of the current stride when the stride period changes, and the peak scaled by the decoded PF proxy follows the plantarflexor demand decoded for the wearer as the walking speed changes.
\end{enumerate}
In this work, H1 to H3 are tested on held-out participants of the laboratory dataset, and H4 on the exoskeleton.

\section{Learning the Shared Locomotor State}
\label{sec:estimator}
\begin{figure*}[t]
\centering
\includegraphics[width=\textwidth]{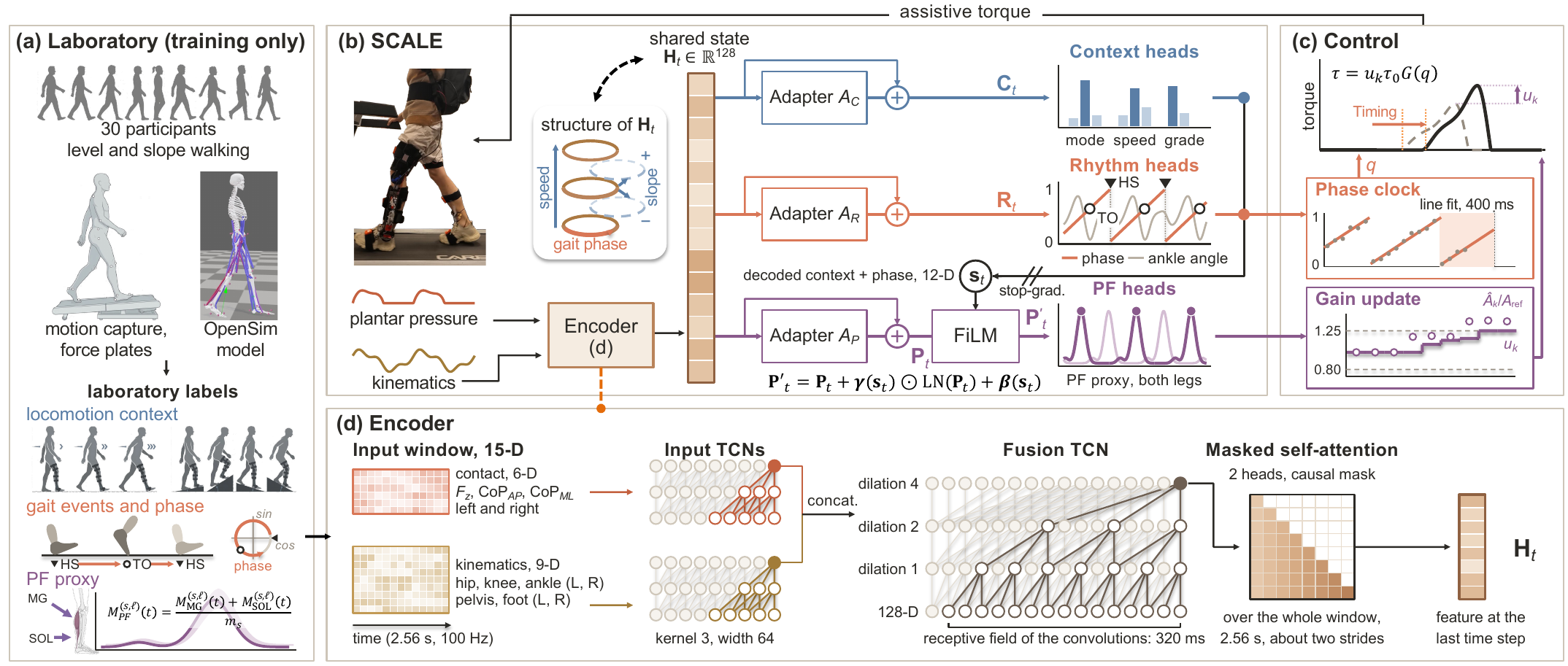}
\caption{SCALE. Contact and kinematic histories are encoded into a shared state, which three adapters route to the context, rhythm, and PF readouts. Laboratory labels serve training and scoring only (dotted).}
\label{fig:aware_overview}
\end{figure*}

SCALE learns the shared locomotor state from a laboratory population. At each sample $t$ it encodes the last $W=256$ samples of the wearable observations, $\mathbf o_{t-W+1:t}$, into one state and decodes from it the locomotor context, the gait rhythm, and the PF proxy (Fig.~\ref{fig:aware_overview}).

\subsection{Shared Encoder and Task-Specific Readouts}
\label{sec:encoder}

\subsubsection{Shared Latent State}
The gait phase, the walking condition, and the plantarflexor demand are aspects of one movement. SCALE therefore represents the sensor history by one state $\mathbf H_t$ of the locomotor system and decodes all readouts from it. The state is learned from data, and its components take their meaning from the readouts, each of which is trained against a laboratory label. It can thus hold the variables of locomotion together with the demand of the wearer and of the stride, which these variables do not determine.

\subsubsection{Encoder}
Contact and kinematic channels are processed by separate causal temporal convolutional network (TCN) branches, concatenated, and passed through a causal fusion TCN. A masked self-attention layer then relates the samples of the fused history to one another over the whole window, so the state can draw on the corresponding phase of the preceding stride, beyond the reach of the convolutions. The mask prevents every query from attending to later samples. The feature at the last time step is the shared state
\begin{equation}
    \mathbf{H}_t = E(\mathbf{o}_{t-W+1:t}),
    \qquad \mathbf{H}_t \in \mathbb{R}^{128}.
    \label{eq:shared_state}
\end{equation}
The convolutions cover 320~ms, and the attention extends the support to the full 2.56-s window, about two strides.

\subsubsection{Readouts}
Three residual adapters route the shared state to the context, rhythm, and PF readouts,
\begin{align}
    \mathbf{C}_t &= \mathbf{H}_t + A_C(\mathbf{H}_t), \\
    \mathbf{R}_t &= \mathbf{H}_t + A_R(\mathbf{H}_t), \\
    \mathbf{P}_t &= \mathbf{H}_t + A_P(\mathbf{H}_t),
    \label{eq:typed_interfaces}
\end{align}
each initialized to the identity, so a readout departs from the shared state only by a learned residual. The context and rhythm heads decode from $\mathbf C_t$ and $\mathbf R_t$. At a given gait phase the plantarflexor demand differs between speeds and grades, so $\mathbf P_t$ is conditioned on the decoded context and phase before the PF heads decode it. Let $\mathbf{s}_t\in\mathbb R^{12}$ collect the decoded probabilities of mode, speed, and grade and the unit-normalized phase vector of both legs. With gradients stopped at $\mathbf s_t$,
\begin{equation}
    \mathbf{P}'_t = \mathbf{P}_t
    + \boldsymbol{\gamma}(\mathbf{s}_t) \odot \mathrm{LN}(\mathbf{P}_t)
    + \boldsymbol{\beta}(\mathbf{s}_t),
    \label{eq:film}
\end{equation}
where $\mathrm{LN}(\cdot)$ is layer normalization and $\odot$ the element-wise product. The projections $\boldsymbol\gamma$ and $\boldsymbol\beta$ are initialized to zero, so the modulation starts as the identity.

The context readout gives the locomotion mode, the speed setting, and the grade. The rhythm readout gives the gait events and the phase of both legs in circular form,
\begin{equation}
    \widehat{\mathbf r}_t =
    [\cos\widehat\phi_L,\,\sin\widehat\phi_L,\,
     \cos\widehat\phi_R,\,\sin\widehat\phi_R]^{\mathsf T},
\end{equation}
which avoids a discontinuity where the phase wraps. The PF readout gives the PF proxy of both legs in $\nmkg$. The estimator is causal, and one forward pass per sample gives the three readouts (Table~\ref{tab:constants}).

\begin{table}[t]
\caption{Configuration of the estimator and its training.}
\label{tab:constants}
\centering
\footnotesize
\begin{tabular}{@{}>{\raggedright\arraybackslash}p{0.30\columnwidth}>{\raggedright\arraybackslash}p{0.64\columnwidth}@{}}
\toprule
Item & Setting \\
\midrule
Input branches & one residual block of width 64 each; two causal convolutions, kernel 3, dilation 1 \\
Fusion and attention & width 128, dilations 1, 2, 4; two-head masked attention \\
Blocks & GELU, layer normalization, dropout 0.1 \\
Parameters & 712,852 \\
Optimization & Adam, learning rate $6\times10^{-4}$, batch 256, at most 100 epochs, early stopping with patience 20, gradient-norm clipping at 1.0 \\
Losses (weight $w_j$) & events: weighted binary cross-entropy (1.0); mode: cross-entropy (0.3); phase: squared error on $(\cos,\sin)$ (0.2), with $w_{\mathrm n}=0.01$; PF proxy: smooth-$L_1$ on the standardized value (0.1); PF shape: smooth-$L_1$ (0.1); speed: cross-entropy (0.05); grade: cross-entropy on slope trials (0.05) \\
\bottomrule
\end{tabular}
\end{table}

\subsection{Biomechanical Supervision and Training Data}
\label{sec:supervision}

\subsubsection{Dataset and Wearable Inputs}
The estimator is trained and evaluated on the K2MUSE dataset \cite{li2026k2muse}. Its 30 able-bodied participants walked without assistance on an instrumented treadmill, on level ground at 0.5, 1.0, and $1.5~\mathrm{m\,s^{-1}}$ and on upward and downward slopes of $5^\circ$ and $10^\circ$ at 0.5 and $1.0~\mathrm{m\,s^{-1}}$. Twenty participants completed all 11 conditions and 10 completed the five conditions at $1.0~\mathrm{m\,s^{-1}}$, with five trials per condition. Observations are sampled at 100~Hz. The 15-dimensional observation vector is
\begin{equation}
\begin{split}
\mathbf{o}_t = [&F_{z,t}^{L},\, \mathrm{CoP}_{AP,t}^{L},\,
\mathrm{CoP}_{ML,t}^{L},\\
&F_{z,t}^{R},\, \mathrm{CoP}_{AP,t}^{R},\,
\mathrm{CoP}_{ML,t}^{R},\\
&\theta_{h,t}^{L},\,\theta_{k,t}^{L},\,\theta_{a,t}^{L},\,
\theta_{h,t}^{R},\,\theta_{k,t}^{R},\,\theta_{a,t}^{R},\\
&\theta_{p,t},\,\theta_{f,t}^{L},\,\theta_{f,t}^{R}]^{\mathsf T},
\end{split}
\label{eq:observation}
\end{equation}
where $F_z$ is the normalized vertical contact force, $\mathrm{CoP}_{AP}$ and $\mathrm{CoP}_{ML}$ are the coordinates of the center of pressure (CoP), $\theta_h$, $\theta_k$, and $\theta_a$ are the sagittal hip, knee, and ankle angles, and $\theta_p$ and $\theta_f$ are the sagittal inclinations of the pelvis and of the foot. The first six channels describe contact and the remaining nine describe kinematics.
Of the 1,350 recorded trials, 14 were excluded for a CoP signal of poor quality.
The inputs are restricted to quantities that wearable sensors can provide, and they are defined as physical quantities and not as the signals of a particular sensor. In the dataset they are computed from force plates and motion capture, and on the exoskeleton from insoles and inertial sensors. The laboratory analysis enters only through the labels, in the sense of learning using privileged information \cite{vapnik2009new}.

\subsubsection{Supervision of the Readouts}
Each frame carries labels for the three readouts. The context labels are the locomotion mode (level, upslope, or downslope), the speed setting, and the grade (defined for slope trials only). Speed and grade are labeled by the treadmill setting of the trial, so the corresponding outputs are categorical. The rhythm labels are the heel strike and the toe-off of each leg, detected from the force plates, and the gait phase of each leg, which advances from 0 to 1 between successive heel strikes and is represented by its cosine and sine. The physical label is the PF proxy of~\eqref{eq:pf_target} for both legs. A generic musculoskeletal model (gait2354) was scaled to each participant, and inverse kinematics, inverse dynamics, and static optimization were run in OpenSim \cite{delp2007opensim} on the motion-capture and force recordings.
The PF proxy is chosen at the level of the plantarflexor module of walking, which is active in late stance and provides body support and forward propulsion \cite{ivanenko2004five,neptune2009modular}. The sum of the two muscles does not depend on the division of load between them, which static optimization assigns by minimizing the sum of squared muscle activations, and it is the level at which an ankle exoskeleton acts.
A training sample pairs the window $\mathbf o_{t-W+1:t}$ with the labels at its last frame $t$.

\subsection{Training Objective}
\label{sec:training}

The encoder and readouts are trained together with one objective, so that every label shapes the shared state. With task set $\mathcal{T}$,
\begin{equation}
    \mathcal{L}
    = \sum_{j\in\mathcal{T}} w_j
      \frac{\sum_t m_t^{(j)}\mathcal{L}_j(t)}{\sum_t m_t^{(j)}},
    \label{eq:multitask_loss}
\end{equation}
where $\mathcal{L}_j(t)$ is the loss of task $j$ at the last frame $t$ of a window and $m_t^{(j)}$ is the validity mask of its label. A missing label removes a frame from that task only.

The loss of each task follows the type of its label. The losses, their weights $w_j$, and the configuration of the network are listed in Table~\ref{tab:constants}. Gait events and locomotion mode have the largest weights, because the other labels are defined with respect to them. The PF shape is the PF proxy divided by its peak over the stance, an auxiliary target used during training only. The phase loss includes the squared deviation of the norm of the decoded $(\cos,\sin)$ from one, with weight $w_{\mathrm n}$.

\section{Characterization of the Shared State}
\label{sec:experiments}
The state of SCALE is characterized on the laboratory dataset, in participants that the model has not seen. Evaluation is leave-one-subject-out over the 30 participants. In each fold the model is trained and normalized on 28 participants, selected on one validation participant, and tested on the held-out participant. Unless stated otherwise, values are means and intervals are 95\% percentile bootstrap intervals over participants.

\subsection{Comparison Models}
\label{sec:comparators}
The supervision is the variable of the comparison. SCALE is compared with two models that share its network and differ in the labels that train it, and with a summary of the input that no label has shaped.
\begin{itemize}[leftmargin=*]
    \item \textbf{Event-and-context model.} The encoder of SCALE with the event and context heads only, trained with the objective~\eqref{eq:multitask_loss} restricted to the events, the mode, the speed, and the grade. It is supervised by the variables of locomotion alone.
    \item \textbf{PF-only model.} The network of SCALE trained with the objective~\eqref{eq:multitask_loss} restricted to the PF proxy. It has the capacity of SCALE and is supervised by the demand alone. With the event-and-context model it separates the two parts of the supervision of SCALE.
    \item \textbf{Input summary.} A fixed set of 225 statistics of the input window. They are the mean and the standard deviation of each of the 15 channels over five consecutive segments of the window, the current values, and the differences of adjacent segment means. The summary shows what the signals hold before any learning.
\end{itemize}
Two low-order decoders show what the contact and kinematic signals give for the demand without a learned state.
\begin{itemize}[leftmargin=*]
    \item \textbf{M1, instantaneous decoder of the PF proxy.} A ridge regression on the current frame of the same leg,
    \begin{equation}
        \begin{split}
        \widehat M_{\PF}(t)&=\mathbf v^{\mathsf T}\mathbf x_t+v_0,\\
        \mathbf x_t&=[F_z,\ \mathrm{CoP}_{AP},\ F_z\,\mathrm{CoP}_{AP},\ \theta_a,\ \theta_f]^{\mathsf T}.
        \end{split}
        \label{eq:m1}
    \end{equation}
    The product of force and CoP is the lever-arm approximation of the ankle moment on which insole-based estimates rely \cite{walters2026optimal}.
    \item \textbf{M2, decoder of the PF proxy with history.} The same regression on $\mathbf z_t=[\mathbf x_t,\ \mathbf x_t-\mathbf x_{t-1},\ \overline{\mathbf x}_t,\ \mathbf x^{\max}_t,\ \mathbf x^{\min}_t]$, where the last three terms are the mean, the maximum, and the minimum of $\mathbf x$ over the preceding 300~ms.
\end{itemize}
All models are fitted and tested on the same folds as SCALE. The decoded phase is compared with a stride-period clock, which extrapolates the phase from the last heel strike at the rate of the preceding stride. The clock is given the true heel strikes of the force plates, so its error contains no error of event detection.

\subsection{Estimation Accuracy on Held-Out Participants}
\label{sec:decoding}
\begin{figure*}[t]
\centering
\includegraphics[width=\textwidth]{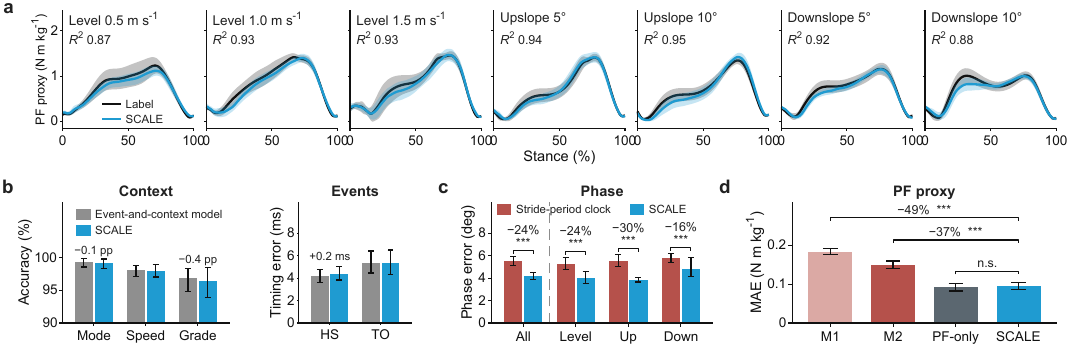}
\caption{Estimation on held-out participants. (a) PF proxy over the stance of one participant. (b) Context accuracy and event timing error, with the difference of SCALE (not significant). (c) Phase error. (d) PF error on the stances scored for the decoders. Means with 95\% bootstrap intervals. Wilcoxon signed-rank test: $^{***}p<0.001$; n.s., not significant.}
\label{fig:accuracy}
\end{figure*}

All three readouts are decoded accurately on participants that the model has not seen (Table~\ref{tab:task_metrics}). Gait events are detected with a macro-F1 of 0.999 at a tolerance of $\pm100$~ms, with a timing error of 4.4~ms at heel strike and 5.4~ms at toe-off. The phase error is 1.1\% of the cycle. Over all frames with a valid label, swing and stance combined, the PF proxy is decoded with $R^2=0.92$ (interval $[0.90,0.94]$; Fig.~\ref{fig:accuracy}(a)). The errors are similar across locomotion modes (Table~\ref{tab:task_metrics}). SCALE trained without the modulation of the PF heads gives the same readouts (PF error 0.076 against $0.074~\nmkg$, Wilcoxon $p=0.43$), so the shared state already supplies the condition and the phase to the PF branch.

One model takes the place of the single-purpose models without loss (Fig.~\ref{fig:accuracy}(b--d)). On events and context SCALE matches the event-and-context model. The paired differences are within 0.4 percentage points in the context accuracies, and their 95\% intervals include zero. Its phase error is 24\% below that of the stride-period clock on the strides that the clock covers ($4.2^\circ$ against $5.5^\circ$, lower in 27 of 30 participants) at constant speed, the condition most favorable to the clock. Its PF error is 49\% and 37\% below those of M1 and M2 and equal to that of the PF-only model (MAE $0.074$ against $0.073~\nmkg$, Wilcoxon $p=0.43$). The two models also do not differ in the error of the stride peak, and the PF-only model follows its variation between strides slightly more closely (correlation 0.77 against 0.73).

Accuracy establishes that the readouts are valid on unseen wearers and leaves open what a model has learned. SCALE and the PF-only model share one accuracy, and a pattern averaged over the other participants already reaches an $R^2$ of 0.84. The content that separates the models is held in the state from which the readouts are decoded.

\begin{table}[t]
\caption{Decoding on held-out participants ($n=30$): all conditions, level, upslope (Up), and downslope (Down) walking. Mean $\pm$ standard deviation. PF errors in $\nmkg$.}
\label{tab:task_metrics}
\centering
\footnotesize
\setlength{\tabcolsep}{1.5pt}
\begin{tabular}{@{}lcccc@{}}
\toprule
Metric & All & Level & Up & Down \\
\midrule
Mode acc. (\%) & $99.2{\pm}2.1$ & $97.8{\pm}7.8$ & $99.3{\pm}2.7$ & $99.9{\pm}0.3$ \\
Speed acc. (\%) & $98.0{\pm}2.7$ & $96.1{\pm}6.0$ & $98.0{\pm}4.8$ & $99.4{\pm}1.3$ \\
Grade acc. (\%) & $96.5{\pm}6.6$ & -- & $96.3{\pm}10.4$ & $96.3{\pm}8.9$ \\
Phase MAE ($^\circ$) & $3.86{\pm}0.79$ & $3.40{\pm}0.84$ & $3.97{\pm}0.88$ & $4.06{\pm}1.01$ \\
PF MAE & $0.074{\pm}0.017$ & $0.083{\pm}0.029$ & $0.068{\pm}0.023$ & $0.073{\pm}0.018$ \\
PF RMSE & $0.110{\pm}0.029$ & $0.120{\pm}0.046$ & $0.096{\pm}0.035$ & $0.106{\pm}0.028$ \\
\bottomrule
\end{tabular}
\end{table}

\subsection{Structure of the Shared State}
\label{sec:structure}
\begin{figure*}[t]
\centering
\includegraphics[width=\textwidth]{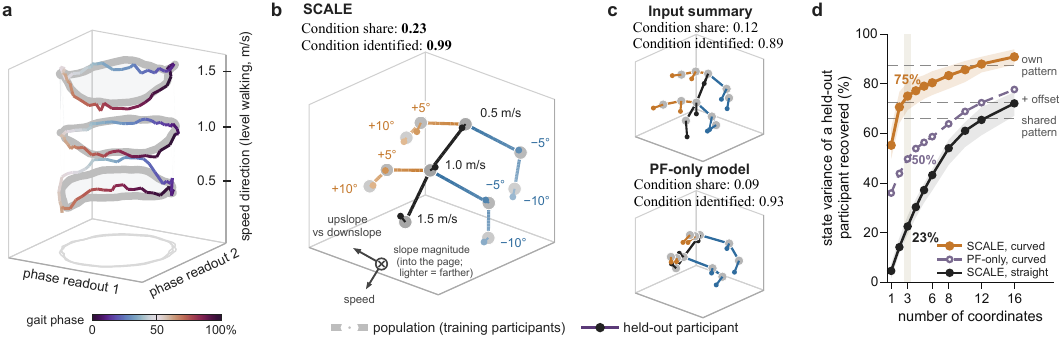}
\caption{Structure of the shared state. Gray: population of the fold; color: a held-out participant. (a) Rings over the gait cycle at the three speeds of level walking. (b) Mean state of the 11 walking conditions: level (black), upslope (orange), downslope (blue). (c) The same map for the input summary and the PF-only model. (d) Variance of the state of a held-out participant recovered from a number of coordinates (mean over 19 participants).}
\label{fig:state_structure}
\end{figure*}
The state learned by SCALE is organized by the variables of locomotion, and a participant that the model has not seen lies on the same structure (Fig.~\ref{fig:state_structure}(a, b)). The structure is analyzed on $\mathbf H_t$, the output of the encoder before the adapters, with the estimator fixed. Each participant is the held-out participant of one fold, and the training participants of that fold form the population. Following~\eqref{eq:state_decomposition}, the variance of the state is divided among the gait phase, the walking condition, the participant, and the individual stride. The comparison of conditions within a participant uses the 19 participants who retain all 11 conditions, and the same analysis is applied to the comparison models (see Appendix).

In the population, the gait phase and the walking condition account for 70\% of the variance of the state, the participant for 19\%, and the variation between strides for 11\%. Over the gait cycle the state traces a closed ring, and the rings of the three walking speeds are ordered along one direction. The walking conditions are laid out along three orthogonal directions defined on the population. One orders the speeds, one runs from level walking to the slopes and orders their grade, and one separates upslope from downslope walking. Each of the three orderings holds in every one of the 19 held-out participants. When each condition of the held-out participant is assigned to the nearest ring of the population, without any adjustment to the participant, the condition is identified in 99\% of the cases and in at least 91\% for every participant.

The structure is inherently low-dimensional. Three coordinates with a physical meaning describe most of the state of an unseen participant (Fig.~\ref{fig:state_structure}(d)). The dimension of a structure is the number of coordinates needed to locate a point on it, and it differs from the number of linear components when the structure is curved. A ring is the simplest case. One coordinate, the phase, locates a point on it, and two linear components are needed to hold it. The state traces rings over the gait cycle, so its dimension is measured by two methods that follow this curvature, and principal components are reported beside them as the linear reference.

The first counts the directions along which the state varies around a point, from nearest-neighbor distances \cite{facco2017estimating}. For a held-out participant it gives about five directions in a state of 128 components, and these hold the gait phase and the variation between strides.

The second describes the whole structure by a few coordinates. An autoencoder fitted to the state of the population gives curved coordinates and is the nonlinear counterpart of principal components, which give straight ones. Three curved coordinates reconstruct 75\% of the variance of the state of a held-out participant. Three principal components reconstruct 23\%, and 16 are needed for 72\%. The three coordinates carry the three variables of locomotion. The gait phase, the speed, and the slope are read from them with $R^2$ between 0.96 and 0.99, against 0.36--0.75 from three principal components (higher in 19 of 19 folds for each variable). They account for what the participants share. The common term $\boldsymbol\mu$ of~\eqref{eq:state_decomposition} is the pattern of phase and condition of the population. It explains 66\% of the variance of a held-out participant and 72\% with the offset of the participant added, and the participant's own pattern $\boldsymbol\mu_s$ explains 87\% (dashed lines in Fig.~\ref{fig:state_structure}(d)).

The two methods give one picture. The state of a held-out participant varies locally along about five directions, and three coordinates of the whole structure recover three quarters of its variance. The condition directions, the rings, and the curved coordinates are all defined on the population and applied to a participant that the model has not seen, without any adjustment. This participant therefore has a place on the structure of the population, and the gait phase, the walking speed, and the slope are the coordinates of that place. This is the content that the estimator carries from the population to a new wearer. H1 is thus supported.

\subsection{Role of the Supervision}
\label{sec:supervision_role}
\begin{table}[t]
\caption{State of SCALE, of the models that share its encoder, and of the input summary (19 participants; stride-level PF on 30).}
\label{tab:state_ablation}
\centering
\footnotesize
\setlength{\tabcolsep}{3.5pt}
\begin{tabular}{@{}lcccc@{}}
\toprule
 & Condition & Participant & Condition & Stride-level \\
Representation & share & share & identification & PF \\
\midrule
Input summary & 0.12 & 0.18 & 0.89 & 0.33 \\
Event-and-context & 0.25 & 0.14 & 0.99 & 0.48 \\
PF-only & 0.09 & 0.35 & 0.93 & 0.50 \\
SCALE & 0.23 & 0.19 & 0.99 & 0.52 \\
\bottomrule
\end{tabular}
\end{table}

The supervision decides how the state is organized (Table~\ref{tab:state_ablation}, Fig.~\ref{fig:state_structure}(c)). A representation of walking can give weight to the walking condition, which a new wearer shares with the population, or to the individual who walks. In the state of SCALE the walking condition holds as much of the variance as the participant. The input summary is shaped by no label, and there the participant outweighs the condition. Three curved coordinates recover 74\% of its variance in a held-out participant, and the gait phase, the speed, and the slope are read from them ($R^2$ above 0.9), so the low dimension is that of walking itself. Its organization is less explicit. The walking condition accounts for about half as much of the variance as in SCALE, and the local dimension exceeds eight. The conditions of a held-out participant lie farther from those of the population, and fewer of them are identified (45\% in the lowest participant). Supervision by the variables of locomotion thus turns a regularity of the signals into a structure on which a new participant is located.

Supervision by the PF proxy alone organizes the state by the individual. In the PF-only model the participant accounts for almost four times as much of the variance as the walking condition and for almost twice as much as in SCALE, and the share of the condition falls below that in the input summary. Three curved coordinates recover 50\% of its variance, against 75\% for SCALE, and the speed is read from them with an $R^2$ of only 0.57 (each lower than for SCALE in 19 of 19 participants, Wilcoxon $p<0.001$). Its local dimension is about seven, against about five (lower for SCALE in all 30 participants), and fewer conditions of a held-out participant are identified. Read by the same linear classifier, the condition of a stance is correct in 96\% of the stances from the state of SCALE and in 91\% from that of the PF-only model (see Appendix). The PF-only model has the accuracy of SCALE on the demand, so this accuracy does not require the structure, and training for it alone does not produce it.

The event-and-context model was never trained on the PF proxy. Its state has the structure of the state of SCALE, the condition is read from it as well as from that of SCALE, and it already concentrates the stride-level demand. Four linear components predict the deviation of the PF proxy of a stride from the mean of its participant and condition with a correlation about one half higher than from the input summary. Adding the PF proxy to the supervision raises this correlation to the level of the PF-only model, and the structure is kept. H2 is thus supported.

\begin{figure*}[t]
\centering
\includegraphics[width=0.95\textwidth]{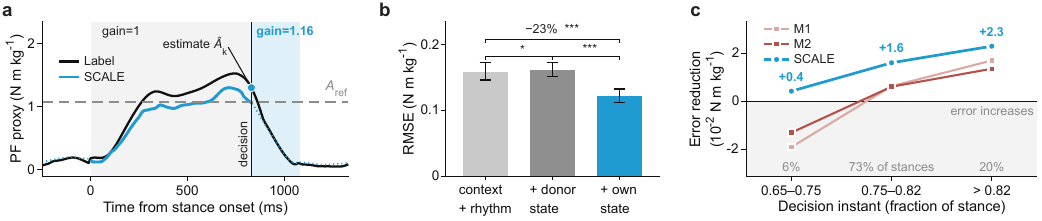}
\caption{From the decoded PF proxy to within-stride assistance. (a) One stance of the replay. (b) State substitution: error of the auxiliary decoder with three inputs (mean, 95\% bootstrap interval). (c) Reduction of amplitude error by decision instant. Wilcoxon signed-rank test: $^{*}p<0.05$, $^{***}p<0.001$.}
\label{fig:model_decision}
\end{figure*}

\subsection{Wearer-Specific and Stride-Specific Demand}
\label{sec:substitution}
Beyond what the walking condition and the gait phase determine, the shared state carries the demand of the individual wearer and of the individual stride. The peak of the PF proxy of a stride has parts of different origin (Table~\ref{tab:pf_partition}). Over the 19 participants with all conditions, the walking condition accounts for most of its variance, which is the part that a schedule on the condition provides. More than a third remains, divided among the dependence on condition specific to the participant, the level of the participant, and the variation between strides.

\begin{table}[htbp]
\caption{Variance of the stride peak of the PF proxy and what the PF readout follows (19 held-out participants).}
\label{tab:pf_partition}
\centering
\footnotesize
\setlength{\tabcolsep}{3.5pt}
\begin{tabular}{@{}lcl@{}}
\toprule
Part & Share & PF readout of SCALE \\
\midrule
Walking condition & 0.62 & $r=0.94$ across conditions \\
Participant by condition & 0.11 & $r=0.57$, condition mean removed \\
Level of the participant & 0.10 & not predicted \\
Between strides & 0.17 & state substitution \\
\bottomrule
\end{tabular}
\end{table}

The readout follows the participant beyond the condition. Within a held-out participant, the decoded peak follows the true peak across conditions closely. Subtracting the mean of the population for each condition from both removes what a schedule provides, and a correlation of 0.57 remains (permutation test, $p<0.001$). The level of the participant is not predicted, and a reference of the same wearer absorbs it.

This dependence enters on the branch of the demand. The shared state holds mainly what participants have in common, and the adapters change the shares of its parts in the direction of their readouts. The context adapter raises the share of the condition by about one half, the rhythm adapter lowers it, and the PF adapter raises the share of the participant from 0.19 to 0.34 (each in 19 of 19 folds, Wilcoxon $p<0.001$). The part that grows on the PF branch concerns the demand of the participant. A linear map fitted on the population predicts how the PF peak of a held-out participant departs from that of the population across conditions. Its correlation is 0.39 from the output of the PF adapter and 0.04 from the shared state (higher in 16 of 19 participants, Wilcoxon $p<0.001$). The individual thus appears as a departure that the PF branch adds to a state that participants share.

The variation between strides is tested on the shared state by state substitution. An auxiliary decoder is fitted with the estimator fixed, on the training participants of each fold, and is evaluated on the held-out participant. It is a small network that predicts the PF proxy from three inputs in turn. These are the decoded context and rhythm alone, the same with the shared state of the same stride, and the same with the shared state of a donor stride. A donor stride belongs to the same participant, mode, speed, grade, and leg, and is taken at the same gait phase within 0.01 of the cycle. It therefore retains what the condition and the phase determine and differs in the stride. Errors are root-mean-square errors computed within each stance and averaged over stances and then participants. The analysis covers 64,549 stances. The auxiliary decoder is specified in the Appendix.

Relative to context and rhythm alone, the state of the same stride lowers the error by 23\%, and the state of a donor stride does not lower it (Fig.~\ref{fig:model_decision}(b)). The error with the state of the same stride is lower than with the donor state in 28 of 30 participants (Wilcoxon $p<0.001$). The same holds for the peak of the stride. On complete stances and within a fixed condition, the correlation of the decoded peak with the true peak rises from 0.30 with context and rhythm alone to 0.65 with the state of the same stride, in all 30 participants, and falls to 0.04 with the state of a donor stride. The shared state therefore carries information about the PF proxy that is specific to the stride. With the dependence on condition specific to the participant, this supports the first part of H3.

This information concerns push-off. In late stance the PF proxy is close to the net ankle moment (median correlation 0.995), so the quantity decoded before toe-off is the amplitude of the push-off of that stride.

\subsection{Stride-Synchronous Demand}
\label{sec:decoders}
The amplitude of a stride is decoded before its toe-off and is closer to the demand of that stride than the nominal amplitude of the wearer is. This second part of H3 is tested on the laboratory dataset, which provides the true demand of every stride. The amplitude is read at a decision instant scheduled from completed stances. With $\widehat T_k$ the median duration of the last three completed stances of the same leg,
\begin{equation}
    t_d^{(k)} = t_0^{(k)} + \left\lceil\frac{\xi\,\widehat T_k}{\Delta t}\right\rceil\Delta t,
    \label{eq:commit_time}
\end{equation}
where $\Delta t=0.01~\mathrm{s}$ is the sampling period and $\xi=0.79$ is the fraction of the stance at which the PF proxy typically reaches its peak. At this instant the amplitude estimate is the maximum of the decoded PF proxy since stance onset,
\begin{equation}
    \widehat A_k
    = \max_{t_0^{(k)}\leq t\leq t_d^{(k)}}
      \widehat M_{\PF,k}(t).
    \label{eq:prefix_max}
\end{equation}
The gain $u_k$ that scales a nominal assistance profile is 1 until $t_d^{(k)}$ and $\clip\bigl(\widehat A_k/(A_{\mathrm{ref}}^{(\kappa)}+\epsilon),\,0.7,\,1.3\bigr)$ afterwards, with $\epsilon=0.05~\nmkg$ and $\clip(z,z_{\min},z_{\max})=\min(\max(z,z_{\min}),z_{\max})$. This rule is referred to as the within-stride update (Fig.~\ref{fig:model_decision}(a)). The reference $A_{\mathrm{ref}}^{(\kappa)}$ is the median of the first 10 valid amplitude estimates of a group, and nominal assistance with $u_k=1$ shares it, so the comparison concerns the adjustment from stride to stride only.

The decoded amplitude carries the demand of the individual stride. Within one participant, condition, and leg, the amplitude decoded by SCALE at the decision instant correlates with the true peak of the stride at $r=0.70$ (interval $[0.67,0.73]$), against $r=0.19$ for the true peak of the preceding stride. A schedule on walking speed and grade fitted on the other participants predicts the stride peak with a relative error of 12\%, against 8\% for SCALE (lower in 25 of 30 participants). Under the same update and on the same stances, the low-order decoders M1 and M2 underestimate the stance peak, and SCALE reduces the amplitude error of~\eqref{eq:amplitude_reduction} about 2.5 times as much as either of them, each scored with its own reference. History improves the trajectory accuracy of the low-order decoder (Fig.~\ref{fig:accuracy}(d)) and leaves its reduction unchanged, so trajectory accuracy does not determine the reduction. SCALE reduces the error in the three ranges of the decision instant, by more where the decision instant falls later in the stance, and the low-order decoders increase it before 75\% of the stance (Fig.~\ref{fig:model_decision}(c)).

\label{sec:replay}
The within-stride update was also run open loop on every stance of the held-out participants, with the stances that receive no update scored at the nominal gain. The amplitude error falls by 10.5\% of the nominal error, in 27 of 30 participants (Wilcoxon $p<0.001$). This supports H3. When the condition of a stance is taken from the state and not from the protocol, the gain of the update departs twice as far from its value under the true condition with the state of the PF-only model as with that of SCALE (see Appendix).

\section{Biomechanics-in-the-Loop Control and Exoskeleton Validation}
\label{sec:assistance}
\begin{figure}[t]
\centering
\includegraphics[width=0.8\columnwidth]{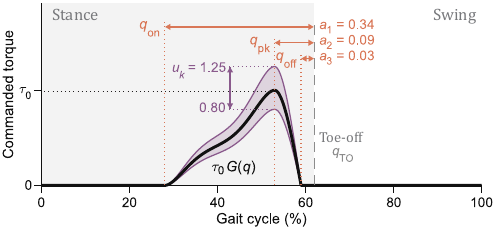}
\caption{Nominal profile for $q_{\mathrm{TO}}=0.62$. The pulse starts, peaks, and ends $a_1$, $a_2$, and $a_3$ before toe-off, and the gain $u_k$ scales it within its bounds.}
\label{fig:profile}
\end{figure}

\subsection{Control Law}
\label{sec:control_law}
\subsubsection{Closed-Loop Formulation}
\label{sec:hardware_controller}
Biomechanics-in-the-loop control places the shared state in the loop of the robot. The exoskeleton acts in parallel with the plantarflexors, and the controller closes a loop through the wearer (Fig.~\ref{fig:aware_overview}). The torque acts on the ankle, the movement of the wearer is measured by the wearable sensors, SCALE estimates the locomotor state from these measurements, and the next command is computed from this state. SCALE thus has the role of the observer of this loop, and the command of stride $k$ is an output feedback on two of its readouts, the decoded phase $\widehat\phi$ and the decoded PF proxy $\widehat M_{\PF}$,
\begin{subequations}
\label{eq:hw_command}
\begin{align}
    \tau_{\mathrm{cmd},k}(t)&=u_k\,\tau_{\mathrm{nom}}\bigl(q(t)\bigr), \label{eq:hw_law}\\
    q(t)&=\widehat\phi(t_a)+\widehat\omega\,(t-t_a), \label{eq:hw_phase}\\
    u_k&=\clip\bigl((1-\lambda)u_{k-1}+\lambda r_{k-1},\,u_{\min},u_{\max}\bigr). \label{eq:hw_gain}
\end{align}
\end{subequations}
In~\eqref{eq:hw_law}, $\tau_{\mathrm{nom}}$ is a nominal profile indexed by the gait phase $q\in[0,1)$ of the current stride, normalized to the gait cycle with $q=0$ at heel strike, and $u_k$ is a dimensionless gain. Equation~\eqref{eq:hw_phase} is the phase feedback. The phase is anchored on the decoded phase at a time $t_a$ and advanced at the rate $\widehat\omega$ over the interval $t-t_a$, which is the only part of the stride that runs without measurement. Equation~\eqref{eq:hw_gain} is the demand feedback. The demand ratio $r_{k-1}=\widehat A_{k-1}/A_{\mathrm{ref}}$ is the peak $\widehat A_{k-1}$ of the decoded PF proxy in the completed stride $k-1$ relative to the reference $A_{\mathrm{ref}}$ of the wearer, and $\lambda\in[0,1]$ sets how much of the decoded demand enters the gain. The two paths act on two time scales. The phase is corrected at every control step of 10~ms, and the gain once per stride.

The three terms of the command have distinct roles. The profile holds the pattern over the gait phase that wearers have in common. The level of the wearer is absorbed by the reference $A_{\mathrm{ref}}$. The gain is driven by the change of the demand with the walking condition, in its common part and in the part specific to the wearer, and by the departure of the individual stride.
This law contains the common controllers as special cases (Table~\ref{tab:special_cases}). With $\lambda=0$ the gain stays at 1 and the amplitude is a fixed peak. With $\lambda=1$ and inactive bounds, the peak of the command is $K_p\widehat A_{k-1}$ with $K_p=\tau_0/A_{\mathrm{ref}}$, which is proportional control on the estimated moment, applied to the peak of the stride, with a gain that is set by the reference of the wearer and is not tuned. With the anchor at the last heel strike and the rate of the preceding stride, $t_a=t_{\mathrm{HS}}$ and $\widehat\omega=1/P_{k-1}$,~\eqref{eq:hw_phase} is a clock that receives one measurement per stride. The proposed controller anchors the phase on the most recent decoded samples and uses $\lambda=0.5$.

\begin{table}[t]
\caption{Special cases of the control law~\eqref{eq:hw_command}. HS: heel strike. $P_{k-1}$: period of the preceding stride.}
\label{tab:special_cases}
\centering
\footnotesize
\setlength{\tabcolsep}{3.5pt}
\begin{tabular}{@{}lccc@{}}
\toprule
Controller & Anchor $t_a$ & Rate $\widehat\omega$ & $\lambda$ \\
\midrule
SP-F: fixed peak, stride-period clock & last HS & $1/P_{k-1}$ & 0 \\
SP-PF: scaled peak, stride-period clock & last HS & $1/P_{k-1}$ & 0.5 \\
PH-F: fixed peak, decoded phase & latest sample & local fit & 0 \\
PH-PF: proposed & latest sample & local fit & 0.5 \\
\bottomrule
\end{tabular}
\end{table}

\subsubsection{Nominal Profile}
\label{sec:profile}
The profile is one pulse per stride, $\tau_{\mathrm{nom}}(q)=\tau_0\,G(q)$, with a base peak $\tau_0$ and a shape $G\in[0,1]$ (Fig.~\ref{fig:profile}). The pulse is placed relative to the phase of toe-off, $q_{\mathrm{TO}}$. It starts at $q_{\mathrm{on}}=q_{\mathrm{TO}}-a_1$, peaks at $q_{\mathrm{pk}}=q_{\mathrm{TO}}-a_2$, and ends at $q_{\mathrm{off}}=q_{\mathrm{TO}}-a_3$, with $a_1>a_2>a_3\ge 0$. With $x=(q-q_{\mathrm{on}})/(a_1-a_2)$ and $y=(q-q_{\mathrm{pk}})/(a_2-a_3)$,
\begin{equation}
\small
\setlength{\arraycolsep}{2pt}
G(q)=
\begin{cases}
x^2\bigl[3-2x+(1-x)^2(b_1+b_2-2b_2x)\bigr], & 0<x\le 1,\\
1-\tfrac{3}{2}y^2+\tfrac{1}{2}y^3, & 0<y<1,\\
0, & \text{otherwise.}
\end{cases}
\label{eq:hw_pulse}
\end{equation}
The rise is a smooth polynomial with zero slope at its two ends, whose shape is set by the coefficients $b_1$ and $b_2$, and the fall is a cubic with zero slope at the peak. The exoskeleton uses $a_1=0.34$, $a_2=0.09$, $a_3=0.03$, $b_1=-1.11$, $b_2=7.05$, and $\tau_0=3~\mathrm{N\,m}$, the same in all conditions.

The shape of the pulse follows the plantarflexor moment of walking, which rises gradually in stance, peaks during push-off, and returns to zero at toe-off \cite{farris2012mechanics}. The profile is a torque delivered by an exoskeleton, which the dataset of unassisted walking does not contain. The coefficients $b_1$ and $b_2$ were therefore fitted by least squares to the mean torque of the biomimetic ankle exoskeleton controller of Walters et al.~\cite{walters2026optimal} in level walking at $1.0~\mathrm{m\,s^{-1}}$. The reference of the wearer is recorded in the same condition, so the profile and the gain $u_k=1$ refer to one walking condition. The rise and the peak time are close to those returned by human-in-the-loop optimization \cite{zhang2017human}.
The pulse is defined relative to toe-off and not to heel strike, so it keeps its relation to push-off when the stance fraction changes with speed. The toe-off phase $q_{\mathrm{TO}}$ is the median phase at insole toe-off over the last three strides.

\subsubsection{Phase Feedback Within the Stride}
\label{sec:timing}
The decoded phase $\widehat\phi$ of the assisted leg advances with the movement of the current stride, so a stride that is shorter or longer than the preceding one is followed while it occurs. A decoded sample reaches the controller with a latency $T_{\mathrm{lat}}$ of about 100~ms between sensing and command. The anchor of~\eqref{eq:hw_phase} is therefore the most recent decoded sample, $t_a=t-T_{\mathrm{lat}}$, and the rate $\widehat\omega$ is the slope of a line fitted by least squares to the unwrapped decoded phase of the last 400~ms. A stride starts when $q$ wraps from 1 to 0. This estimate is referred to as the phase clock.

The interval $t-t_a$ sets the timing error. If the true phase advances at the rate $\omega$, the error of~\eqref{eq:hw_phase} is $(\widehat\omega-\omega)(t-t_a)$, the error of the rate times the interval that runs without measurement. For the phase clock this interval is $T_{\mathrm{lat}}$ throughout the stride. For a clock anchored at heel strike it grows over the stride. The pulse ends at the phase $q_{\mathrm{off}}$, which this clock reaches at the time $q_{\mathrm{off}}P_{k-1}$ after heel strike, and in a stride of period $P_k$ its end is displaced by
\begin{equation}
    \Delta t_{\mathrm{off}}=q_{\mathrm{off}}\,(P_{k-1}-P_k),
    \label{eq:sp_shift}
\end{equation}
that is, by the fraction $q_{\mathrm{off}}\approx0.6$ of the change of the stride period. The phase clock shortens the interval without measurement from $q_{\mathrm{off}}P_k$ to $T_{\mathrm{lat}}$, about one sixth of it. A constant offset of the decoded phase shifts $q$ and $q_{\mathrm{TO}}$ alike, so the pulse keeps its position relative to toe-off.

\subsubsection{Demand Feedback From Stride to Stride}
\label{sec:update}
A gain proportional to the plantarflexor demand keeps the assistance at a constant fraction of the plantarflexor moment of the wearer. Assistance derived from measured muscle dynamics has the same dependence. Profiles individualized from ultrasound images of the soleus have higher peaks at higher speeds and on upward slopes \cite{nuckols2021individualization}. The gain is therefore the amplitude of the decoded PF proxy relative to a reference of the same wearer, which provides this dependence in every stride from wearable signals.

In~\eqref{eq:hw_gain}, $\widehat A_{k-1}$ is the maximum of the decoded PF proxy over the completed stride $k-1$. The PF proxy peaks late in push-off, its maximum is known only once the proxy has begun to fall, and a decoded sample reaches the controller about 100~ms after sensing. The amplitude of the current stride therefore arrives after its pulse has peaked, and the completed stride gives the most recent full estimate of the demand. The reference $A_{\mathrm{ref}}$ is the median decoded PF peak of 20 stances of zero-torque walking on level ground at $1.00~\mathrm{m\,s^{-1}}$, so that it does not depend on the assistance, and it is fixed thereafter. The exoskeleton uses $\lambda=0.5$, $u_{\min}=0.80$, and $u_{\max}=1.25$, with $u_0=1$ when assistance starts.

Between its bounds,~\eqref{eq:hw_gain} is a first-order filter of the demand ratio. For a constant ratio the gain converges to it, and the peak of the command is then $K_p\widehat A$, a constant fraction of the decoded demand. At $\lambda=0.5$ a fluctuation of the decoded peak that is independent between strides reaches the gain with one third of its variance. After a step of the demand the gain reaches half of the step 1.5 strides after the demand does, and it follows a gradual change with a lag of $1/\lambda=2$ strides. A constant scale error of the decoder for a wearer multiplies $\widehat A_{k-1}$ and $A_{\mathrm{ref}}$ alike and leaves $u_k$ unchanged.

The loop closes through the wearer, because the assistance can change the demand that is decoded. To first order this dependence is
\begin{equation}
    r_k=\bar r_k+\sigma\,(u_k-1),
    \label{eq:loop_model}
\end{equation}
where $\bar r_k$ is the demand ratio at the nominal gain and $\sigma$ is the sensitivity of the decoded demand to the assistance. With~\eqref{eq:hw_gain} the gain then follows the recursion
\begin{equation}
\begin{split}
    u_{k+1}&=\clip\bigl(\alpha\,u_k+\lambda\,(\bar r_k-\sigma),\,u_{\min},\,u_{\max}\bigr),\\
    \alpha&=1-\lambda\,(1-\sigma).
\end{split}
    \label{eq:loop_gain}
\end{equation}

\begin{proposition}
\label{prop:loop}
Consider the control law~\eqref{eq:hw_command} with $0<\lambda\le1$ and $0<u_{\min}\le u_{\max}$.
\begin{enumerate}[label=(\roman*),leftmargin=*]
\item For any value of the readouts and an initial gain within the limits, $0\le\tau_{\mathrm{cmd},k}(t)\le u_{\max}\tau_0$.
\item Let~\eqref{eq:loop_model} hold with $1-2/\lambda<\sigma<1$ and a constant $\bar r_k=\bar r$. From any initial gain, $u_k$ converges to the unique fixed point $u^\star=\clip\bigl((\bar r-\sigma)/(1-\sigma),\,u_{\min},\,u_{\max}\bigr)$, with $|u_k-u^\star|\le|\alpha|^k\,|u_0-u^\star|$.
\item For a varying $\bar r_k$ under the same condition on $\sigma$,
\begin{equation}
    |u_k-u^\star|\le|\alpha|^k\,|u_0-u^\star|+\frac{\lambda}{1-|\alpha|}\,\sup_{j<k}|\bar r_j-\bar r| .
    \label{eq:loop_bound}
\end{equation}
\end{enumerate}
\end{proposition}
The proof is given in the Appendix.
The demand feedback is thus stable, with its saturation included, for $1-2/\lambda<\sigma<1$, and a bounded variation of the demand gives a bounded variation of the gain. The sensitivity $\sigma$ is measured in the experiment. The command is in addition limited in rate and set to zero when the foot is not in contact with the ground.

\subsection{Experimental Setup}
\label{sec:hardware_experiment}
\begin{figure}[t]
\centering
\includegraphics[width=0.7\columnwidth]{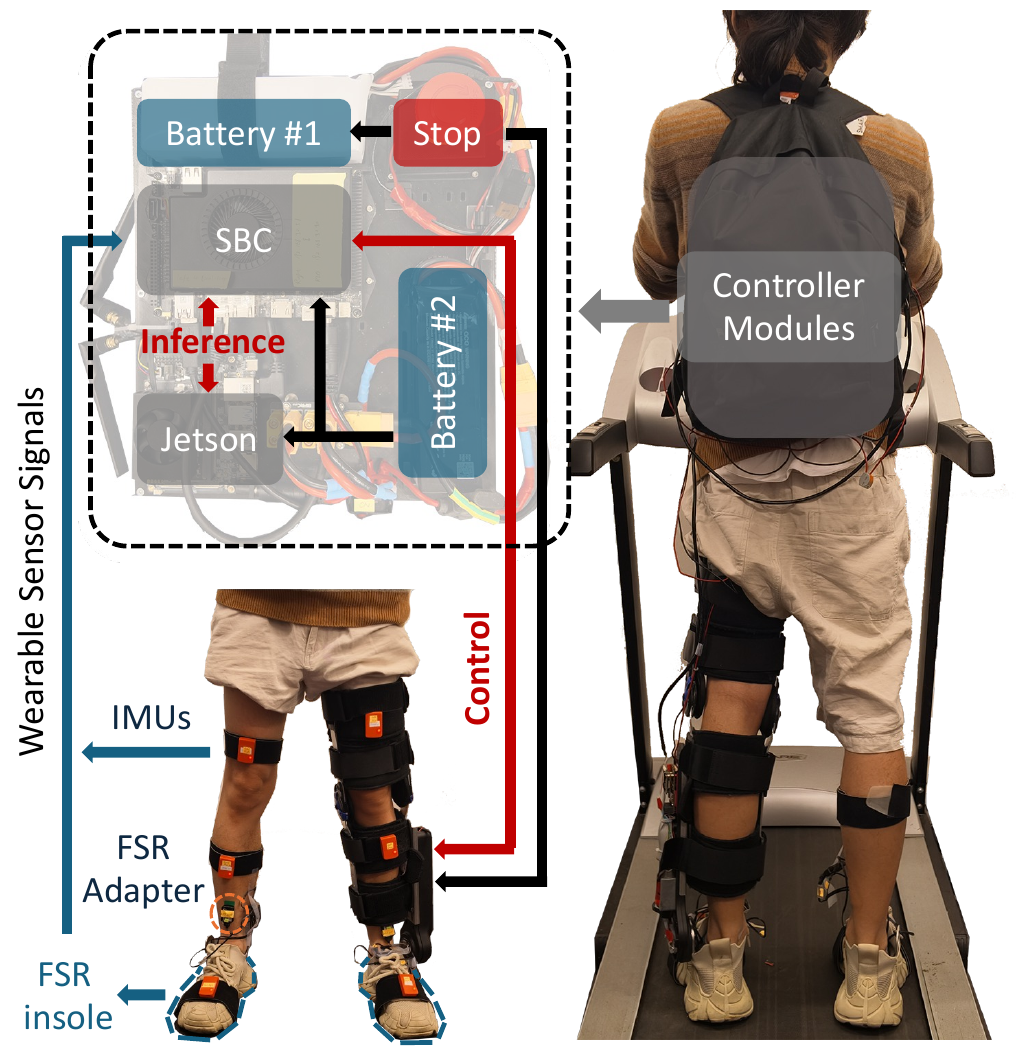}
\caption{Exoskeleton system. The inertial measurement units and the force-sensing insoles (FSR) feed the estimator on the embedded computer (Jetson). The single-board computer (SBC) runs the controller and commands the motor of the ankle--foot orthosis.}
\label{fig:hardware}
\vspace{-0.5 cm}
\end{figure}

The exoskeleton experiment tests H4, that the state characterized on the laboratory dataset holds in the loop of a robot. The experiment differs from the dataset in four respects. The participants are new, the signals come from insoles and inertial sensors, the walking speeds lie between those of the dataset, and the assistance acts on the gait from which the state is estimated. The experiment first examines the readouts under these differences. It then tests whether the phase feedback keeps the assistance synchronized with push-off when the stride period changes, and whether the demand feedback scales the assistance with the demand decoded for each wearer.

\begin{figure}[b]
\centering
\includegraphics[width=0.95\columnwidth]{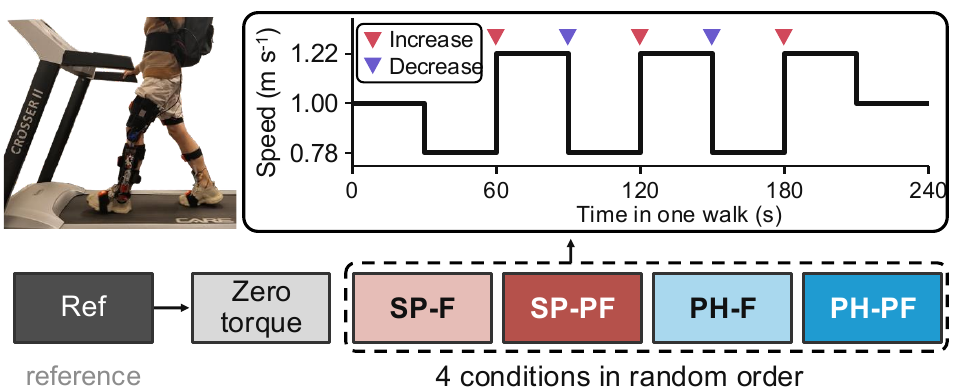}
\caption{Protocol. Top: treadmill speed in one walk, with the analyzed speed changes. Bottom: walks of a session, the four controllers in random order.}
\label{fig:hw_protocol}
\end{figure}

\subsubsection{Exoskeleton System}
\label{sec:system}
The system consists of an ankle exoskeleton, wearable sensors, and two computation units (Fig.~\ref{fig:hardware}). The exoskeleton is a motorized ankle--foot orthosis (AFO) worn on one leg. A 75-W brushless motor (maxon EC-i~30) drives its joint through a 138:1 transmission, and the drive (Synapticon SOMANET) runs in torque mode at 1~kHz. An encoder on the output shaft measures the joint angle after the transmission, free of its backlash, and is used to monitor the joint. The sensors are seven inertial measurement units (Xsens MTw Awinda), worn on the pelvis and on both thighs, shanks, and feet, and a four-channel force-sensing insole under each foot (Delsys Trigno). The inertial measurement units give the sagittal angles of the pelvis and the lower limbs. The hip, knee, and ankle angles are differences of the sagittal orientations of adjacent segments, and the pelvis and foot angles are inclinations with respect to gravity, which do not depend on the walking direction. The insoles give the normal force and the CoP under each foot. Their four signals are sampled at 519~Hz, filtered over a 40-ms window, and resampled to 100~Hz. A single-board computer (LattePanda Sigma) forms the observation from these quantities and runs the controller at 100~Hz. The estimator runs on an embedded computer (NVIDIA Jetson Orin), with a median inference time of 3.3~ms per frame. At each sample it returns the locomotor state of the wearer, from which the controller computes the torque command of the AFO.

\subsubsection{Protocol}
Seven healthy participants (six men and one woman; body mass $63.4\pm11.5$~kg, height $1.72\pm0.07$~m, age $28.9\pm5.4$~years, mean $\pm$ standard deviation) walked on a treadmill with the exoskeleton on the left ankle. The experimental protocol was approved by the Comit\'e de protection des personnes Sud-Ouest et Outre-Mer~II (approval No.~2024-A02569-38). The calibration requires no motion capture. The inertial sensors were calibrated to the body segments from a sitting and a standing posture at the start of the session, and the insoles were calibrated once for each participant on a force plate. The estimator was used as trained on the laboratory dataset, and none of its parameters was adapted to the device, to the sensors, or to the participants. The exoskeleton is unilateral, and the controller used the readouts of the left leg.

The experiment compares the four controllers of Table~\ref{tab:special_cases}. They share the profile $\tau_{\mathrm{nom}}$, the toe-off event, and the base peak $\tau_0$, and they differ in the source of the phase (stride-period clock, SP, or phase clock, PH) and of the peak (fixed, F, or PF-scaled, PF).
A zero-torque walk served as the control. Each walk lasted 4~min and alternated in 30-s blocks between 0.78, 1.00, and $1.22~\mathrm{m\,s^{-1}}$ (Fig.~\ref{fig:hw_protocol}). The session began with 4~min of walking with the device for familiarization and with a reference recording (Ref) of zero-torque walking at $1.00~\mathrm{m\,s^{-1}}$, which gives $A_{\mathrm{ref}}$. The participants then walked with the four controllers in random order, with 2~min of rest between walks. The timing analysis uses the three increases from 0.78 to $1.22~\mathrm{m\,s^{-1}}$ and the two decreases from 1.22 to $0.78~\mathrm{m\,s^{-1}}$ of each walk. The base peak $\tau_0=3$~N\,m corresponds to 0.038--$0.059~\nmkg$. A further walk at $1.00~\mathrm{m\,s^{-1}}$ alternated blocks of about 60~s with a fixed peak of 0 and 3~N\,m, to observe the response of the readouts to assistance.

Timing is evaluated on strides 1--3 after each speed change, with one speed change as the unit of analysis. Within these strides the stride period completes 85\% of its change after speed increases and 89\% after decreases (medians). The primary outcome was specified before each session. It is the time for which the commanded torque exceeds 0.05~N\,m after insole toe-off following a speed increase. Secondary outcomes are the slope of the command end time against the change of stride period, and, after speed decreases, the end of the command relative to toe-off and the peak plantarflexion of the AFO joint. The two clocks are compared within each participant by an exact permutation test over speed changes. Across participants, each outcome is reduced to one median per participant and controller, and the four controllers are compared by the Friedman test, with Kendall's $W$ as the effect size, followed by exact Wilcoxon signed-rank tests of the planned contrasts. The amplitude is evaluated in steady walking by the commanded peak at each speed and by the peak torque delivered at the joint, reported as a ratio between speeds, with Spearman's rank correlation across participants.
\begin{figure*}[t]
\centering
\includegraphics[width=\textwidth]{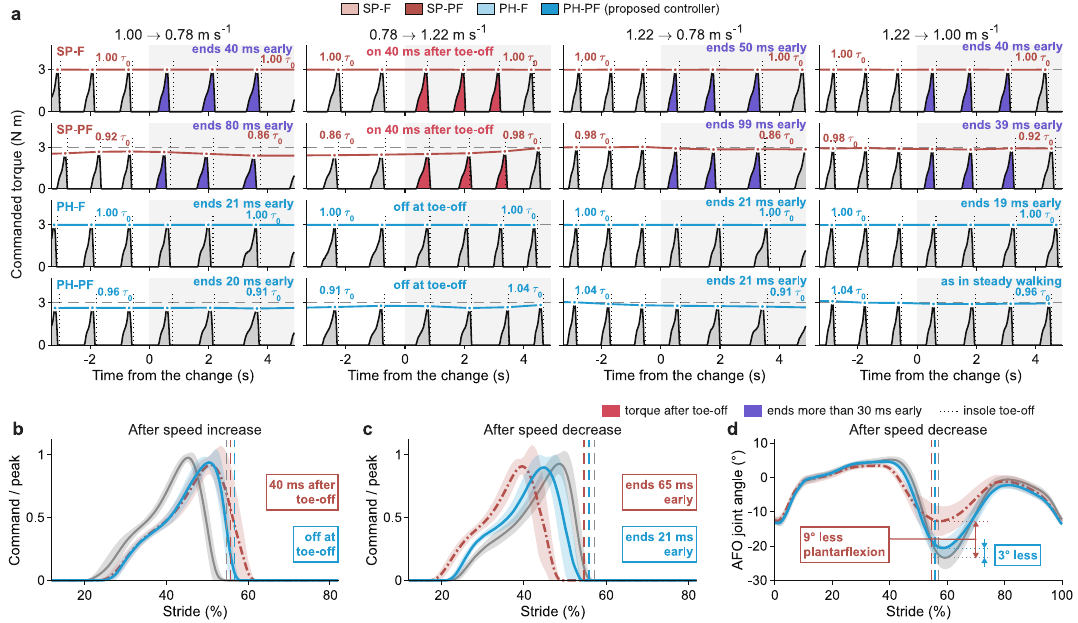}
\caption{Commanded torque of one participant under the four controllers. (a) Time series around four speed changes, with the commanded peak relative to $\tau_0$. Pulses of strides 1--3 after a change are colored when torque remained after toe-off (red) or the command ended more than 30~ms earlier than in steady walking (violet). (b, c) Command over the normalized stride after speed increases and decreases. (d) AFO joint angle after speed decreases. Gray: steady walking at the new speed.}
\label{fig:hw_timeline}
\end{figure*}

\begin{figure*}[t]
\centering
\includegraphics[width=\textwidth]{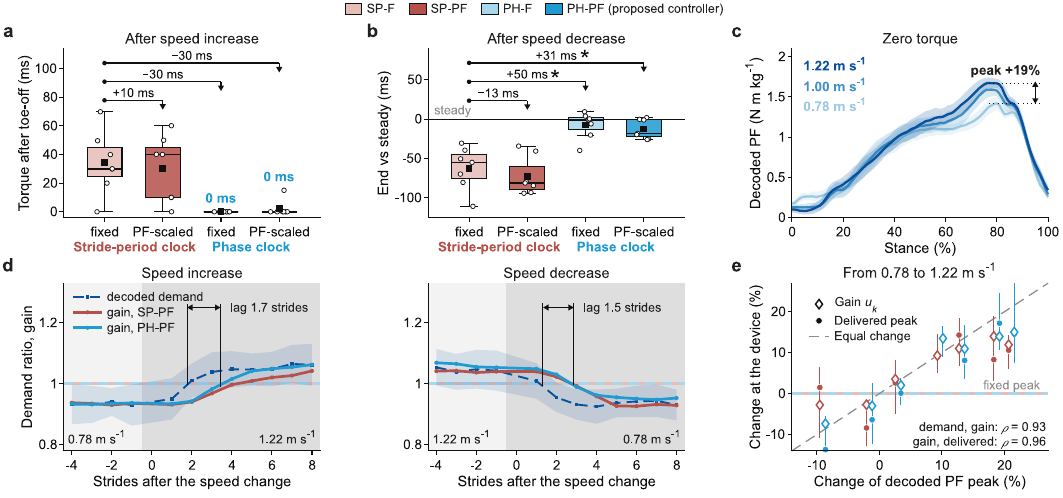}
\caption{Outcomes of the exoskeleton experiment (seven participants, one point each). (a) Torque after toe-off in strides 1--3 after speed increases. (b) End of the command after speed decreases, relative to steady walking at the new speed. Lines: median difference from SP-F (exact Wilcoxon signed-rank test, Holm-corrected: $^{*}p<0.05$). (c) Decoded PF proxy of one participant in zero-torque walking. (d) Demand ratio and gain through the speed changes. (e) Change of the gain and of the delivered peak against the change of the decoded PF peak.}
\label{fig:hw_summary}
\end{figure*}

\subsection{Readouts From Wearable Sensors and Under Assistance}
\label{sec:hw_readouts}
The readouts held on the device. With wearable sensors and zero torque, the readouts varied from stride to stride as in the dataset. At $1.00~\mathrm{m\,s^{-1}}$ the decoded phase at insole toe-off had a robust standard deviation of 0.006--0.010 of the cycle between strides, and the decoded PF peak changed by 2.2--4.5\% between successive strides, against 0.007 of the cycle and 2.2\% in the dataset. Offsets in level do not enter the command, which takes the PF proxy relative to $A_{\mathrm{ref}}$ and the phase relative to $q_{\mathrm{TO}}$.

The readouts were nearly unaffected by the assistance. In the walk with alternating blocks, switching the peak between 0 and 3~N\,m changed the decoded PF peak by $-2$ to $+5$\% and the decoded phase at toe-off by at most 0.006 of the cycle. The sensitivity $\sigma$ of~\eqref{eq:loop_model} thus lies between $-0.02$ and $0.05$, far inside the range of Proposition~\ref{prop:loop}.

The readouts also covered conditions between those of the dataset. The speeds of the experiment, 0.78 and $1.22~\mathrm{m\,s^{-1}}$, are not among its speeds. In a further zero-torque walk of one participant at $1.00~\mathrm{m\,s^{-1}}$, the treadmill was inclined to $2.9^\circ$ and $6.0^\circ$, which are not grades of the dataset. The grades of the context readout are the discrete grades of the dataset. It assigned all strides but one of the level segments to level walking, divided the strides of the lower slope between level walking and the $5^\circ$ upslope, and assigned all strides of the higher slope to upslope walking. On the device the readouts kept the properties that they have on laboratory inputs, as H4 states.

\subsection{Synchronization Through Changes of Speed}
The phase clock kept the assistance synchronized with push-off through every change of speed, and the stride-period clock lost this synchronization. Assistance is synchronized with a stride when its pulse lies within the push-off of that stride and ends before toe-off. In steady walking both clocks kept this synchronization. Commands ended $37.2\pm5.9$~ms before toe-off (mean $\pm$ standard deviation over participants), and the end of the command differed between the clocks by less than 10~ms in six participants and by 20~ms in one.

After speed increases the strides shorten, and the stride-period clock carried the pulse beyond toe-off, into swing, in every participant (median 10--50~ms over the first three strides). The phase clock ended the pulse before toe-off in every participant ($p\le0.015$ in each; Fig.~\ref{fig:hw_timeline}(a, b), Fig.~\ref{fig:hw_summary}(a)). Across participants the four controllers differed (Friedman test, $\chi^2(3)=13.4$, $p=0.004$, $W=0.64$), and the difference lay between the clocks (median 35~ms, Wilcoxon signed-rank test, $p=0.016$). The end of the command shifted by 0.53--0.74~ms per millisecond of change in stride period with the stride-period clock, as~\eqref{eq:sp_shift} predicts, and by at most 0.19~ms with the phase clock, so the phase clock followed most of a change within the stride in which it occurred.

After speed decreases the strides lengthen, and the pulse of the stride-period clock ended early, 76--152~ms before toe-off against 42--80~ms with the phase clock (Fig.~\ref{fig:hw_timeline}(c), Fig.~\ref{fig:hw_summary}(b); Friedman test, $\chi^2(3)=16.9$, $p<0.001$, $W=0.80$; stride-period against phase clock, median 52~ms earlier, $p=0.016$). The assistance ended while push-off was still under way, and the last part of push-off received no torque. The push-off of the assisted joint was shortened with it. The peak plantarflexion of the AFO joint was 5.9--$13.1^\circ$ smaller than in steady walking, against $-1.9$ to $4.4^\circ$ with the phase clock (Fig.~\ref{fig:hw_timeline}(d)). The two directions show one mechanism. A clock renewed once per stride applies the timing of the preceding stride, so its error follows the change of the stride period in sign and size, as~\eqref{eq:sp_shift} predicts, and the phase decoded within the stride removes it.

The synchronization did not depend on the peak rule. After speed increases the two peak rules did not differ with either clock (stride-period clock, $p=0.58$; Fig.~\ref{fig:hw_summary}(a)). The timing part of H4 thus held in every participant.

\subsection{Scaling With the Decoded Demand of the Wearer}
The PF-scaled peak changed with the decoded demand of each participant (Fig.~\ref{fig:hw_timeline}(a), Fig.~\ref{fig:hw_summary}(c, e)). In the four participants whose decoded demand rose between 0.78 and $1.22~\mathrm{m\,s^{-1}}$, by 10--21\%, the gain rose by 9--15\%. In the other three the demand changed by at most 9\%, and so did the gain. Across the seven participants the two changes were correlated (Spearman $\rho=0.93$, $p=0.003$). At most 2.2\% of the strides of a walk reached a limit of~\eqref{eq:hw_gain}. The dependence of the decoded demand on walking speed differed between participants, and each wearer received a peak with his or her own dependence.

The scaling also reached the joint (Fig.~\ref{fig:hw_summary}(e)). The ratio of the peak torque delivered with the PF-scaled peak to that delivered with the fixed peak changed with speed as the gain did, by 8--17\% in the four participants whose demand rose, and across participants the two changes were correlated ($\rho=0.96$, $p<0.001$). Through the changes between the two speeds, the commanded peak followed the decoded amplitude ratio with a lag of 1.2--1.9 strides in the four participants whose decoded demand changed clearly with speed (Fig.~\ref{fig:hw_summary}(d)). This is close to the lag of 1.5--2 strides expected from~\eqref{eq:hw_gain}. The amplitude part of H4 held as well, in the command and at the joint. The scaling was the same under both clocks, and the proposed controller combines the two effects.

\section{Discussion}
\label{sec:discussion}

\subsection{Accuracy and the Content of the State}
Accuracy on held-out participants shows that an estimator transfers, and the analysis of its state shows the content that it transfers. The structure of the state of SCALE agrees with the organization of locomotion in a few muscle synergies with one rhythm \cite{ivanenko2004five,neptune2009modular} and with models of gait kinematics on phase, speed, and slope \cite{embry2018modeling}. Compared with such a designed state, the learned state has the same organization and holds in addition the demand of the wearer and of the stride.

\subsection{The Wearer as a Departure on a Shared State}
The state separates what individuals have in common from what belongs to the wearer and to the stride. The common part is known before the wearer puts on the device, and the individual appears on the branch of the demand as the wearer's own dependence on the walking condition. The control law follows this decomposition, and no parameter was fitted to a held-out participant or to the wearer of the device.

Learned estimators are usually treated as black boxes, which limits their use in a robot that acts on a wearer. The shared state brings interpretability at the level that a controller needs. Every signal that enters the control law has a biomechanical definition and is scored against a laboratory label, and the state from which these signals are decoded has a measured organization that unseen wearers share. The controller can therefore be analyzed and bounded as a feedback law, and each signal can be replaced by its conventional counterpart to attribute its effect.

The shared state complements the methods that individualize assistance on the wearer. Human-in-the-loop optimization and ultrasound imaging give the profile that suits an individual in a walking condition \cite{zhang2017human,nuckols2021individualization}, and the shared state gives the phase and the demand of every stride without a procedure. An optimized profile can replace $\tau_{\mathrm{nom}}$, and the gain then scales it with the demand of each stride.

\subsection{The State in the Loop of the Robot}
In the exoskeleton experiment each readout replaced one conventional signal, and each replacement removed an error of a different kind. Other clocks built on the stride period did not close the gap in replay. Following the speed increases, the pulse ended after toe-off in 100 of 126 strides with the stride-period clock, in 45 with the period extrapolated linearly as $2P_{k-1}-P_{k-2}$, and in 17 with the phase clock. The phase therefore has to be estimated within the stride.

The demand can be read within the stride or at its end, and the two forms of the update are one rule under two delays, which is to use the most recent amplitude that has reached the controller. On the exoskeleton the delay was about 100~ms, of which inference took 3.3~ms. A readout fitted on the shared state carries stride-specific information 100~ms ahead in 28 of 30 participants, which would return the loop to the stride itself.

The control law describes the assistance of a stride by its placement and its amplitude. One waveform per participant scaled by one gain per stride reproduces 95\% of the energy of the PF proxy in the dataset, and a profile whose shape also follows the decoded PF proxy is the next step. The context readout does not appear in the control law. Its role lies in the estimator, where its supervision organizes the state.

\subsection{Limitations}
The PF proxy is derived from a musculoskeletal model and is not a measured muscle force, and its absolute value depends on the scaling of the model. The controller uses it as a ratio to a reference of the same wearer, which removes an error of scale and not an error of shape. The laboratory results come from one dataset of treadmill walking, in which the within-stride update was evaluated in replay. In the exoskeleton experiment, walking speed was the only condition varied, and the peak torque was limited to 3~N\,m (0.038--$0.059~\nmkg$) by the physical prototype. The experiment therefore tests whether the readouts time and scale the command, and the benefit to the wearer and the response of the PF readout at higher torque remain to be evaluated. The assistance profile was the same for all wearers.

\section{Conclusion}
This work examined the knowledge that a wearable robot holds about a wearer it has not seen. An unseen wearer lies on the structure of a locomotor state learned from a population under biomechanical supervision, which the gait phase, the walking speed, and the slope describe. Supervision by the variables of locomotion gives the state this organization, and supervision by the demand alone organizes it by the individual. On this organization the state carries the demand of the individual wearer and of the current stride. On an ankle exoskeleton, with new participants, other sensors, and no retraining, the state kept the assistance synchronized with push-off through changes of walking speed and scaled its peak with the demand decoded for each wearer. A new wearer is thus described to the robot by a state that people share and by a departure on it, learned once from a population and applied to the individual wearer in every stride.

\appendix[Methods of the Analyses]
\subsection{Labels and Training}
The PF label of a leg is taken from static optimization when the anteroposterior ground-reaction force of that leg is available and the leg passes checks against the net ankle moment of inverse dynamics. The checks are a correlation of at least 0.90, ratios of peak and of root-mean-square value between 0.5 and 1.5, a reserve torque at the ankle of at most 10\%, and saturation of the two muscles in at most 25\% of the frames. Where this force was lost, the label is derived from the net ankle moment in downslope walking at $10^\circ$, which concerns 3.6\% of the training frames with an amplitude label, and the leg is masked otherwise. A masked leg enters only the losses of the other tasks. Twenty-one further trials of two participants with a distorted CoP remained in the training data and are left out of every score. In each fold, training stops 20 epochs after the best epoch on the validation participant. Epochs are ranked first by the event and context accuracy on the validation participant relative to the event-and-context model of the fold, and then by the validation loss of the phase and the PF proxy. In four folds no epoch passes the first criterion, and the best epoch by the loss is kept.

\subsection{Structure of the Shared State}
The analyses of Sections~\ref{sec:structure} and~\ref{sec:supervision_role} use the state at the last frame of the window. The gait cycle of each leg is divided into 50 equal intervals of phase, and 20 frames of steady walking are drawn for each participant, condition, leg, and interval. Each dimension is standardized on the training participants of the fold. Every analysis is fitted on the training participants of the fold and scored on its held-out participant.

In~\eqref{eq:state_decomposition}, $\boldsymbol\mu_s(c,\phi)$ is the mean state of participant $s$ in condition $c$ and phase interval $\phi$, and $\boldsymbol\mu(c,\phi)$ its mean over participants. The variance of the balanced sample is the trace of its covariance, and it divides exactly into five parts. The phase, the condition, and their interaction are the parts of $\boldsymbol\mu(c,\phi)$ about its mean. The participant is the part of $\boldsymbol\delta_s$, and the variation between strides is that of $\boldsymbol\eta_t$. The ring of a condition is the sequence of its 50 mean states, and the distance between two rings is the mean distance between their states at the same phase.

The local dimension is the TwoNN estimate \cite{facco2017estimating}, computed from the ratio of the distances of each point to its second and first nearest neighbors, on one random frame per gait cycle of the held-out participant. The curved coordinates are given by an autoencoder whose encoder and decoder have two hidden layers of 256 units and a bottleneck of $d$ units. It is fitted to the standardized state of the training participants, with early stopping on the validation participant, and the best of three seeds is kept. The recovered variance is $1-\mathrm{SSE}/\mathrm{SST}$ on the held-out participant, with the total about the mean of that participant. The gait phase, the speed, and the slope are read from the coordinates by a regression on the 10 nearest neighbors, fitted on the training participants. Principal components fitted on the same frames are scored likewise.

\subsection{Demand in the Shared State}
For each stance the state is averaged over 50--79\% of the stance, and the state and the true stance peak are expressed as deviations from the mean of their participant, condition, and leg. A partial least-squares regression with four components, fitted on the training participants, predicts the deviation of the peak, and its correlation is computed on the held-out participant. For the dependence specific to the participant, a ridge regression fitted on the training participants maps the departure of the mean state of a participant from the population mean of a condition to the departure of the stride peak, with the penalty chosen by cross-validation grouped by participant. The partition of Table~\ref{tab:pf_partition} is a least-squares fit of the mean peak of each participant and condition on the two factors, weighted by the number of stances (42,130 stances).

Each auxiliary decoder is a multilayer perceptron with two hidden layers of 128 units, fitted on the training participants of the fold with the estimator fixed, with 10 seeds. The decoders with the state of the same stride and with the donor state share capacity and seeds. For the prediction a short time ahead, decoders of the same form predict the PF proxy 100~ms later from the context, the rhythm, the true current PF proxy, and the state of the same stride or of a donor stride, and the error is lower with the former in 28 of 30 participants. The condition classifier of Section~\ref{sec:supervision_role} is a multinomial logistic regression on the 11 conditions, fitted on the fixed state of the training participants and applied to the probabilities averaged from stance onset to the decision instant. Its condition replaces that of the protocol in the replay of Section~\ref{sec:decoders}, and the sources are compared on the 57,695 stances with an update under each.

\subsection{Replay of the Within-Stride Update}
A stance is scored when its PF label is valid over the complete stance and its true peak is at least $0.2~\nmkg$. Completed stances of 300--1500~ms enter the duration history, which is reset at each trial. The reference persists across the trials of a group, and the stance that completes it is not scored. A stance keeps the nominal gain when fewer than three completed stances are available or when contact is lost before the decision instant. M1 and M2 are fitted on every fifth frame of 13 participants of the fold, with the penalty selected on one further participant.

\subsection{Exoskeleton Experiment}
The command is limited to 7.5~N\,m and to a rate of 100~N\,m\,s$^{-1}$, and it is set to zero when the normal force of the left insole falls below 100~N. Of the latency of 100~ms, 81~ms is the processing of the insole signals. A speed change begins with the first stride whose period leaves the range of the preceding steady block, $\pm5\%$ of its median, and strides 1--3 are counted from it. The delivered torque is computed from the motor current. The half crossing of a series around a speed change is the stride, interpolated linearly, at which it reaches the midpoint between its mean over strides $-4$ to $-1$ and its mean over strides $+6$ to $+8$. The lag is the half crossing of the commanded peak minus that of the decoded demand ratio. The sensitivity $\sigma$ is the difference of the median decoded PF peak between the blocks at 3 and at 0~N\,m, divided by $A_{\mathrm{ref}}$.

\subsection{Proof of Proposition~\ref{prop:loop}}
\begin{IEEEproof}
(i) follows from $\tau_{\mathrm{nom}}=\tau_0G$ with $G\in[0,1]$ and from $u_k\in[u_{\min},u_{\max}]$. The condition on $\sigma$ gives $|\alpha|<1$ and $1-\alpha>0$. The function $\clip$ is nonexpansive, $|\clip(x)-\clip(y)|\le|x-y|$, so two solutions $u_k$ and $u'_k$ of~\eqref{eq:loop_gain} driven by $\bar r_k$ and $\bar r'_k$ satisfy
\begin{equation}
    |u_{k+1}-u'_{k+1}|\le|\alpha|\,|u_k-u'_k|+\lambda\,|\bar r_k-\bar r'_k| .
    \label{eq:loop_contraction}
\end{equation}
For $\bar r_k=\bar r'_k=\bar r$ the map of~\eqref{eq:loop_gain} is a contraction of factor $|\alpha|$ on $[u_{\min},u_{\max}]$ and has a unique fixed point. Let $\tilde u=(\bar r-\sigma)/(1-\sigma)$. If $\tilde u$ lies within the bounds, it solves the recursion without the bounds and is the fixed point. If $\tilde u>u_{\max}$, then $\alpha\,u_{\max}+\lambda(\bar r-\sigma)-u_{\max}=(1-\alpha)(\tilde u-u_{\max})>0$ and the map returns $u_{\max}$, and the case $\tilde u<u_{\min}$ is symmetric. This gives (ii). Setting $u'_k=u^\star$ and $\bar r'_k=\bar r$ in~\eqref{eq:loop_contraction} and summing the geometric series gives (iii).
\end{IEEEproof}

\bibliographystyle{IEEEtran}
\bibliography{AWARE_revised_references}

\end{document}